\documentclass[journal,transmag]{IEEEtran}

\ifCLASSINFOpdf
\usepackage{graphicx}  % enables \includegraphics

\usepackage{amsmath}
\usepackage{amssymb}
\usepackage{cuted}
\usepackage{multirow}

\begin{document}

\title{\textbf{NeuSOGA2.5D: Multi-View Neuro-Symbolic Implicit Geometric Abstraction}}

\author{%
\IEEEauthorblockN{%
Qingde Li\textsuperscript{1},
Qingqi Hong\textsuperscript{2},
Zihan Li\textsuperscript{3}, and
Jie Tian\textsuperscript{4},~\IEEEmembership{Fellow,~IEEE}}\\[4pt]
\IEEEauthorblockA{\textsuperscript{1}Computer Science, School of Digital and Physical Sciences, University of Hull, HU6 7RX, UK}\\
\IEEEauthorblockA{\textsuperscript{2}The Institute of Artificial Intelligence, Xiamen University, Xiamen, China}\\
\IEEEauthorblockA{\textsuperscript{3}Department of Bioengineering, University of Washington, Seattle, WA, USA}\\
\IEEEauthorblockA{\textsuperscript{4}Institute of Automation, Chinese Academy of Sciences, Beijing, China}
}

% The paper headers
\markboth{Preprint. Under review.}%
{Shell \MakeLowercase{\textit{et al.}}: Bare Demo of IEEEtran.cls for IEEE Transactions on xxxx Journals}

\IEEEtitleabstractindextext{%

%==============================

\begin{abstract} 

\begin{abstract}

Reconstructing accurate, watertight 3D geometry from sparse multi-view observations is essential across robotics, autonomous systems, and mixed reality. Conventional pipelines face persistent trade-offs: discrete volumetric grids and extracted meshes introduce spatial aliasing, high memory overhead, and discretization artifacts that perforate thin structures or seal fine openings; neural implicit and learned depth-fusion methods require per-scene optimization or opaque network weights with limited analytical guarantees; and classical rational splines or uniform basis functions can oscillate across sharp depth discontinuities.

We present \textbf{NeuSOGA2.5D}, a training-free, zero-ground-truth (zero-GT) neuro-symbolic framework that reconstructs a single closed-form, $C^2$-continuous, pure piecewise-polynomial 3D implicit solid from calibrated 2.5D observations. Supporting both direct calibrated 2.5D sensor/synthetic views and unstructured multi-view RGB captures lifted into tight foreground-centered \emph{canonical Euclidean orthographic frames}, NeuSOGA2.5D eliminates $1/z$ projective distortion and perspective frustum faceting. Without accessing ground-truth alpha masks, the neural-geometric front-end extracts depth-domain exterior contours and nested interior holes refined via non-shrinking Taubin fairing. The symbolic core then converts each view into a 2D area implicit polygon spline paired with an overshoot-free $C^1$ tensor-product Partial Shape-Preserving Spline (PSPS) depth surface (using harmonic slopes and compatible mixed twist) and depth-consistency halfspace.

Per-view silhouette and depth occupancies are fused via a symmetric, balanced binary-tree $\min_{2,\delta}$ (\texttt{soft\_min2}) intersection blending reduction---forming a piecewise polynomial of degree at most three evaluated \emph{strictly via floating-point additions and multiplications}, with zero rational divisions, transcendental evaluations, or intermediate meshing. In terms of runtime performance, NeuSOGA2.5D builds the complete symbolic solid in \textbf{0.22s} mean steady-state time without per-scene training and renders unseen views directly via mesh-free ray-marching in as little as \textbf{0.31s/view}. Across all eight \textbf{NeRF-Synthetic} scenes using strictly three views and zero GT supervision, it achieves a mean Novel Silhouette IoU of \textbf{86.6\%} (+7.4\% over discrete TSDF fusion) and a Novel $Z$-MAE of \textbf{0.0605}, while on real-world multi-view captures (\texttt{fox}) and 3D ground-truth benchmarks, tight canonical orthographic encoding reaches \textbf{93.04\%} Novel Silhouette IoU and reduces 3D Chamfer Distance by \textbf{26.3\%} and normal roughness by \textbf{14.5\%} over perspective encoding.

\end{abstract}

\end{abstract}

%==================================

\begin{IEEEkeywords}
Neuro-Symbolic AI; Explainable Geometric Intelligence; Point Cloud Reconstruction; Symbolic Geometry; Geometric Abstraction; Implicit Splines; Partial Shape-Preserving Splines; Functional Representations; Constructive Solid Geometry; CAD Reconstruction
\end{IEEEkeywords}}

% make the title area
\maketitle

%\begin{figure*}[t] 
%\centering \includegraphics[width=\textwidth]{filename} 
%\caption{ Illustration of the NeuSOGA2.5D ... ...}
%\label{fig:biplane} \end{figure*}

\IEEEdisplaynontitleabstractindextext

\IEEEpeerreviewmaketitle

%====================================

\section{Introduction}
\label{sec:introduction}

\begin{figure*}[t]
    \centering
    \includegraphics[width=\textwidth]{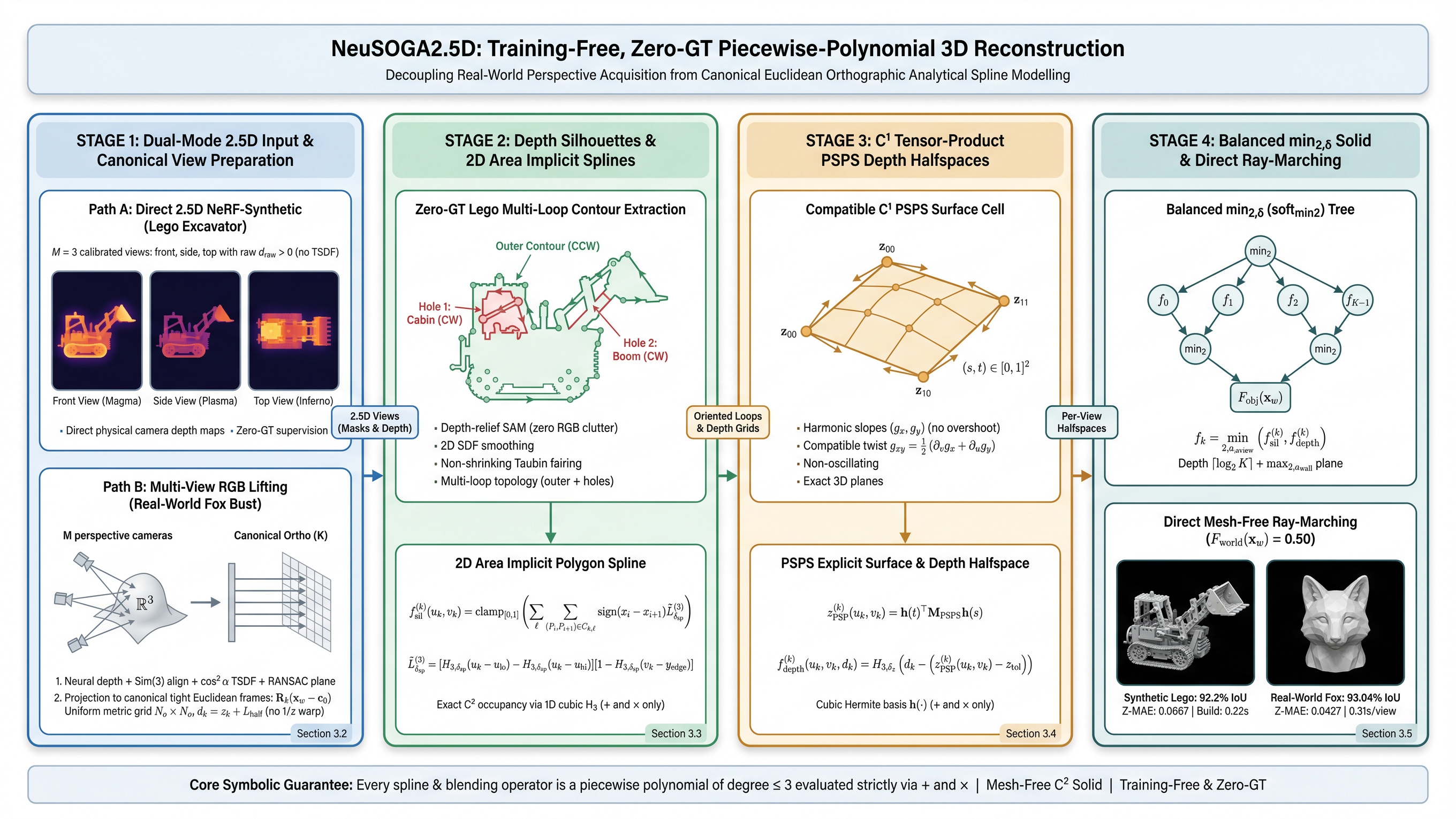}
\caption{\textbf{Overview of the training-free, zero-GT NeuSOGA2.5D piecewise-polynomial 3D reconstruction pipeline.} \textbf{Stage~1 (Dual-Mode 2.5D Input \& Canonical View Preparation):} Supports direct calibrated 2.5D sensor/synthetic views (e.g., $M=3$ views on \texttt{lego} with raw depth $d_{\mathrm{raw}}>0$, bypassing $\mathrm{Sim}(3)$, TSDF fusion, and RANSAC plane fitting) as well as unstructured multi-view RGB captures lifted via $\mathrm{Sim}(3)$ alignment, $\cos^2\alpha$-weighted world TSDF fusion, and RANSAC plane isolation into $K$ tight foreground-centered canonical Euclidean orthographic frames (eliminating $1/z$ projective distortion). \textbf{Stage~2 (Zero-GT Silhouettes \& 2D Area Implicit Splines):} Extracts zero-GT exterior contours (counter-clockwise) and nested interior holes (clockwise) refined via 2D SDF smoothing and non-shrinking Taubin fairing, then evaluates $C^2$-continuous 2D area implicit polygon splines $f_{\mathrm{sil}}^{(k)}(u_k,v_k)$~\cite{li2009piecewise} via separable cubic $H_3$ edge kernels~\cite{li2006constructive}. \textbf{Stage~3 ($C^1$ Tensor-Product PSPS Depth Halfspaces):} Constructs overshoot-free $C^1$ tensor-product Partial Shape-Preserving Splines (PSPS)~\cite{li2011partial} using Fritsch--Carlson harmonic slopes and compatible mixed twist $g_{xy}$ to form smooth depth-consistency halfspaces $f_{\mathrm{depth}}^{(k)}(u_k,v_k,d_k)$. \textbf{Stage~4 (Balanced $\min_{2,\delta}$ Solid \& Direct Ray-Marching):} Combines per-view occupancies via $\min_{2,\delta}$ (\texttt{soft\_min2})~\cite{li2007smooth} and fuses views through a symmetric balanced binary-tree reduction (plus optional $\max_{2,\delta}$ supporting-plane union) into a closed-form solid evaluated strictly via additions and multiplications. Direct mesh-free ray-marching at $F_{\mathrm{world}}(\mathbf{x}_w) = 0.50$ achieves \textbf{92.2\%} Novel Silhouette IoU and \textbf{0.0667} Novel $Z$-MAE on \texttt{lego} (\textbf{0.22s} mean steady-state build time across NeRF-Synthetic) and \textbf{93.04\%} mean Novel Silhouette IoU with \textbf{0.31s/view} rendering on real-world \texttt{fox} (\textbf{Ortho $8\rightarrow 3$}).}
\label{fig:pipeline_overview}
\end{figure*}

Multi-view 2.5D sensing is a foundational component of modern spatial perception. RGB-D cameras, stereo rigs, structured-light sensors, time-of-flight devices, and LiDAR scanners naturally acquire image-plane observations paired with depth measurements along viewing rays. Across autonomous vehicles, robotic manipulation, digital twins, industrial inspection, and mixed reality, reliable 3D geometry is essential for collision avoidance, contact planning, occlusion handling, and physical interaction. Because individual 2.5D views observe only visible surfaces and omit occluded interiors, transforming sparse 2.5D observations into accurate, watertight 3D solids---without losing thin structures or artificially sealing genuine openings---remains a central challenge in geometric reconstruction.

Over the past decades, reconstruction pipelines have converged on three dominant paradigms: discrete volumetric fusion (occupancy grids, TSDF integration, voxel hashing), per-scene neural optimization (NeuS, Neuralangelo, MonoSDF, RegNeRF), and learned feed-forward or primitive-based representations (SparseNeuS, 3D Gaussian Splatting). While these methods achieve impressive visual quality, they encode geometry inside discretized voxel grids, opaque network weights, or collections of fitted primitives rather than closed-form analytical constructs. Discrete grids suffer from spatial aliasing and high memory overhead that perforate thin structures or close fine openings, whereas neural implicit pipelines require per-scene optimization and offer limited analytical guarantees.

This raises a fundamental question: \emph{if calibrated 2.5D observations already contain explicit spatial information, must 3D shape be recovered through volumetric discretization or learned optimization, or can watertight solids be constructed directly through observation-driven geometric abstraction?} Neuro-Symbolic Geometric Abstraction (NeuSOGA)~\cite{li2026neusoga} and NeuSOGA3D~\cite{li2026neusoga3d} recently introduced an explainable paradigm in which geometric structure is transformed into continuous symbolic representations via analytical abstraction operators. However, existing NeuSOGA frameworks focus on symbolic shape representation and do not address the problem of reconstructing complete 3D solids directly from sparse, calibrated 2.5D observations---where thin structures, nested openings, grazing-angle depth discontinuities, and cross-view occlusions must be resolved simultaneously without ground-truth silhouettes.

To bridge this gap, we introduce \textbf{NeuSOGA2.5D}, a training-free, zero-ground-truth (zero-GT) neuro-symbolic framework that reconstructs a single closed-form, $C^2$-continuous, pure piecewise-polynomial implicit solid $F_{\mathrm{world}}(\mathbf{x}_w) \in [0,1]$ from strictly three calibrated 2.5D views. Building directly upon smooth unit step functions and constructive explicit/implicit fitting~\cite{li2006constructive}, 2D implicit polygon splines~\cite{li2009piecewise}, Partial Shape-Preserving (PSP) splines~\cite{li2011partial}, and piecewise-polynomial blending operations~\cite{li2007smooth}, NeuSOGA2.5D replaces voxelization, meshing, and neural optimization with compactly supported analytical occupancy fields that support direct inside/outside classification, constructive set operations, and mesh-free iso-surface raytracing.

Figure~\ref{fig:pipeline_overview} illustrates the end-to-end \textbf{NeuSOGA2.5D} pipeline across four stages, highlighting reconstruction on \texttt{lego} alongside real-world multi-view validation. In \textbf{Stage~1}, calibrated 2.5D depth and RGB observations (such as the three views on \texttt{lego}, bypassing $\mathrm{Sim}(3)$ alignment, volumetric TSDF fusion, and plane fitting) or unstructured multi-view RGB captures (lifted via $\mathrm{Sim}(3)$ registration, $\cos^2\alpha$-weighted world TSDF fusion, and RANSAC plane isolation into tight foreground-centered canonical Euclidean orthographic frames to avoid $1/z$ projective distortion) supply the input views. In \textbf{Stage~2}, zero-GT segmentation and 2D SDF smoothing with non-shrinking Taubin fairing extract counter-clockwise outer contours and clockwise interior holes, which are converted into $C^2$-continuous 2D area implicit polygon splines $f_{\mathrm{sil}}^{(k)}(u_k,v_k)$~\cite{li2009piecewise} using separable cubic $H_3$ edge kernels~\cite{li2006constructive}. In \textbf{Stage~3}, overshoot-free $C^1$ tensor-product Partial Shape-Preserving Splines (PSPS)~\cite{li2011partial} fit smooth explicit depth surfaces using Fritsch--Carlson harmonic slopes and compatible mixed twist $g_{xy}$, forming depth-consistency halfspaces $f_{\mathrm{depth}}^{(k)}(u_k,v_k,d_k)$. Finally, in \textbf{Stage~4}, per-view silhouette and depth occupancies are combined via piecewise-polynomial intersection blending $\min_{2,\delta}$ (\texttt{soft\_min2})~\cite{li2007smooth} and fused through a symmetric balanced binary-tree reduction (plus optional $\max_{2,\delta}$ supporting-plane union) into a closed-form piecewise-polynomial solid evaluated strictly via additions and multiplications. Direct mesh-free ray-marching at $F_{\mathrm{world}}(\mathbf{x}_w) = 0.50$ achieves a \textbf{0.22s} mean steady-state symbolic build time across NeRF-Synthetic (\textbf{92.2\%} Novel Silhouette IoU on \texttt{lego}) and \textbf{0.31s/view} rendering on canonical orthographic \texttt{fox} (\textbf{93.04\%} mean IoU).

\noindent\textbf{The main contributions of this work are summarized as follows:}

\begin{itemize}
    \item \textbf{NeuSOGA2.5D: A Unified Dual-Mode Neuro-Symbolic Reconstruction Framework.}
    We introduce \textbf{NeuSOGA2.5D}, a training-free, zero-ground-truth (zero-GT) neuro-symbolic framework that reconstructs a closed-form, $C^2$-continuous, pure piecewise-polynomial 3D implicit solid $F_{\mathrm{world}}(\mathbf{x}_w)\in[0,1]$ from sparse observations. Unlike neural implicit fields, Gaussian splatting, or learned reconstruction networks, NeuSOGA2.5D performs reconstruction through analytical geometric abstraction rather than per-scene gradient optimization. It unifies two sensing regimes under a single symbolic core: direct calibrated 2.5D depth inputs (RGB-D or synthetic views, bypassing volumetric fusion) and unstructured multi-view RGB captures lifted into a synchronized world manifold, yielding a final representation free of voxel grids, triangle meshes, or learned shape priors.

    \item \textbf{Zero-GT Neural-to-Symbolic Silhouette Abstraction.}
    We formulate a zero-GT contour abstraction pipeline that bridges pre-trained foundation-model segmentation (Meta SAM) with constructive geometric modelling. Combining foveated/depth-domain segmentation with interior-hole prompting, 2D signed-distance smoothing, and non-shrinking Taubin fairing, the pipeline extracts clean counter-clockwise outer boundaries and clockwise interior holes without ground-truth alpha masks and converts them directly into $C^2$-continuous 2D area implicit polygon splines~\cite{li2009piecewise} via separable cubic $H_3$ edge kernels~\cite{li2006constructive}.

    \item \textbf{Canonical Euclidean Orthographic Framing and $C^1$ PSPS Depth Halfspaces.}
    To eliminate $1/z$ projective distortion and perspective frustum faceting in multi-view RGB reconstruction, we decouple perspective sensor acquisition from symbolic modelling by projecting synchronized 3D observations onto $K$ tight foreground-centered \emph{canonical Euclidean orthographic frames}. Across both input paths, we construct overshoot-free $C^1$ tensor-product Partial Shape-Preserving Splines (PSPS)~\cite{li2011partial} using Fritsch--Carlson harmonic slopes and compatible mixed twist $g_{xy}$ to form smooth depth-consistency halfspaces, which are fused with silhouette splines through a symmetric, balanced binary-tree $\min_{2,\delta}$ (\texttt{soft\_min2}) reduction~\cite{li2007smooth}.

    \item \textbf{Pure Piecewise-Polynomial Solid Representation for Direct Evaluation.}
    Every spline and constructive blending operator in NeuSOGA2.5D is a compactly supported piecewise polynomial of degree at most three evaluated \emph{strictly via floating-point additions and multiplications}---avoiding rational divisions, transcendental evaluations, and intermediate meshing. The resulting explicit solid is compact, analytically differentiable, and directly ray-marchable, supporting geometric reasoning, exact iso-surface visualization, and downstream physical or robotic analysis.

    \item \textbf{Comprehensive Validation Across Synthetic, Real-World, and 3D Ground-Truth Benchmarks.}
    Across all eight \textbf{NeRF-Synthetic} scenes using strictly three views and zero GT supervision, NeuSOGA2.5D achieves \textbf{86.6\%} mean Novel Silhouette IoU (\textbf{+7.4\%} over discrete TSDF-$128^3$ fusion) and \textbf{0.0605} Novel $Z$-MAE in \textbf{0.22s} mean steady-state build time, while demonstrating strong resilience to depth noise and background clutter. On real-world multi-view captures (\texttt{fox}) and 3D ground-truth benchmarks, tight canonical orthographic encoding further reaches \textbf{93.04\%} Novel Silhouette IoU, reduces 3D Chamfer Distance by \textbf{26.3\%} and surface normal roughness by \textbf{14.5\%} over perspective encoding, and renders unseen views via direct mesh-free ray-marching in \textbf{0.31s/view}.
\end{itemize}

The remainder of this paper is organized as follows. Section~II reviews related work in 2.5D/3D reconstruction, discrete volumetric fusion, neural implicit modelling, and spline-based geometric abstraction. Section~III details the dual-mode 2.5D input and canonical Euclidean orthographic framing, zero-GT contour extraction and 2D area implicit polygon splines, compatible $C^1$ tensor-product PSPS depth halfspaces, and balanced binary-tree $\min_{2,\delta}$ constructive solid fusion. Section~IV presents multi-scene NeRF-Synthetic benchmarks, perspective versus canonical orthographic validation on real-world and 3D ground-truth data, progressive and component ablations, discrete volumetric baseline comparisons, and sensor-noise stress tests. Finally, Section~V summarizes our findings, limitations, and directions for future work.

%======================== Related work =====================
\section{Related Work}
\label{sec:related_work}

\subsection{Depth-Driven Volumetric Fusion and Sparse-View Visual Hulls}
\label{sec:rw_volumetric}

Transforming incomplete 2.5D depth observations into coherent 3D geometry is a long-standing problem across robotics, autonomous driving, and mixed reality. Classical depth-fusion pipelines integrate range measurements into discretized spatial grids, beginning with probabilistic occupancy-grid mapping~\cite{elfes1989occupancy} and real-time Truncated Signed Distance Function (TSDF) fusion in KinectFusion~\cite{newcombe2011kinectfusion}. Subsequent systems---including Voxel Hashing~\cite{niessner2013voxelhashing}, ElasticFusion~\cite{whelan2015elasticfusion}, BundleFusion~\cite{dai2017bundlefusion}, and Voxblox~\cite{oleynikova2017voxblox}---improved scalability, loop closure, and memory efficiency. More recently, learned depth- and scene-completion methods such as DeepLiDAR~\cite{qiu2019deeplidar} and CompletionFormer~\cite{zhang2021completionformer} have addressed sparse or noisy range inputs using neural priors. However, discrete volumetric grids inherently trade spatial resolution against memory and suffer from voxel aliasing that can perforate thin structures or seal fine openings.

In sparse-view settings, classical shape-from-silhouette and visual-hull methods intersect calibrated 2D contours to bound 3D occupancy, while space-carving techniques incorporate photoconsistency and visibility constraints to refine concavities. While geometrically transparent, pure silhouette intersection cannot recover interior concavities, and discrete voxel carving remains sensitive to resolution limits and grazing-angle dropouts. NeuSOGA2.5D retains the geometric clarity of multi-view silhouette and depth intersection, but replaces discrete voxel grids with continuous, $C^2$-smooth piecewise-polynomial occupancy fields and a sub-pixel cross-view visibility guard.

\subsection{Neural Implicit, Feed-Forward, and Gaussian-Based Reconstruction}
\label{sec:rw_neural_3dgs}

Modern 3D reconstruction has largely shifted toward continuous learned representations and explicit differentiable primitives. Early neural implicit models such as DeepSDF~\cite{park2019deepsdf}, Occupancy Networks~\cite{mescheder2019occupancy}, ConvONet~\cite{peng2020convolutional}, and IF-Net~\cite{chibane2020ifnet} demonstrated that neural networks can encode continuous signed-distance or occupancy fields. Following Neural Radiance Fields (NeRF)~\cite{mildenhall2020nerf} and its accelerated variants (Instant-NGP~\cite{mueller2022instantngp}, mip-NeRF~\cite{barron2022mipnerf}, Zip-NeRF~\cite{barron2023zipnerf}), neural surface reconstruction methods---including NeuS~\cite{wang2021neus}, VolSDF~\cite{yariv2021volsdf}, Geo-NeuS~\cite{fu2022geoneus}, MonoSDF~\cite{yu2022monosdf}, Neuralangelo~\cite{li2023neuralangelo}, and PermutoSDF~\cite{rosu2023permutosdf}---coupled signed-distance fields with volume rendering for high-fidelity surface recovery. To handle sparse viewpoints, approaches such as RegNeRF~\cite{niemeyer2022regnerf}, SparseNeuS~\cite{wang2022sparseneus}, FreeNeRF~\cite{yang2023freenerf}, SparseFusion~\cite{zhou2023sparsefusion}, and recent 2025--2026 frameworks~\cite{han2025sparserecon,xiang2025geometricprior,xie2026testtime,huang2026none2all} introduce frequency regularization, multi-view feature consistency, test-time adaptation, or diffusion priors.

To bypass per-scene optimization, feed-forward and generative models---including PIFu~\cite{saito2019pifu}, PIFuHD~\cite{saito2020pifuhd}, and LRM~\cite{hong2024lrm}---infer 3D geometry directly from limited views via large-scale 3D pretraining. In parallel, 3D Gaussian Splatting (3DGS)~\cite{kerbl2023gaussiansplatting} has popularized explicit anisotropic Gaussian primitives, with numerous geometry-aware extensions integrating signed-distance constraints, normal/depth supervision, and SLAM~\cite{guedon2024sugar,peng2025gsdfslam,kim2026gausdf,jia2025mndgs,chopra2026physgs,meuleman2026globalconsistency}. Despite strong visual fidelity, all of these paradigms encode 3D geometry inside opaque network weights, learned 3D priors, or collections of optimized primitives rather than closed-form analytical solids.

\subsection{Spline, Constructive, and Piecewise-Polynomial Geometric Modelling}
\label{sec:rw_splines}

Analytical implicit modelling naturally supports inside/outside queries, Boolean operations, differential analysis, and watertight surface generation. Early scattered-data implicit reconstruction relied on globally supported radial basis functions~\cite{carr2001rbf} and variational implicit surfaces~\cite{turk2002variational}, while later implicit B-spline methods~\cite{rouhani2015implicitbspline} and adaptive spline families---such as hierarchical splines~\cite{forsey1988hierarchical}, T-splines~\cite{sederberg2003tsplines}, and truncated hierarchical B-splines~\cite{giannelli2012thb}---demonstrated the value of compact local support.

NeuSOGA2.5D builds directly upon a unified family of non-rational, piecewise-polynomial geometric modelling operators. \emph{Constructive implicit fitting}~\cite{li2006constructive} introduced smooth unit step functions and smooth gate functions to partition domains and blend locally fitted explicit or implicit primitives with controllable continuity and accuracy. To combine implicit solids without losing local shape fidelity, \emph{smooth piecewise-polynomial blending operations}~\cite{li2007smooth} introduced upper and lower smooth absolute functions that yield $C^n$-continuous, blending-range-controllable Boolean operators. Extending these constructions to arbitrary 2D partitions, \emph{2D piecewise algebraic (implicit polygon) splines}~\cite{li2009piecewise} define compactly supported, non-negative, partition-of-unity bivariate basis functions over general polygons for implicit modelling, while \emph{Partial Shape-Preserving (PSP) splines}~\cite{li2011partial} apply the same piecewise-polynomial basis to explicit/parametric curve and surface modelling with flexible shape-preservation control. NeuSOGA2.5D unifies all four primitives into a single multi-view 2.5D-to-3D reconstruction pipeline.

\subsection{Neuro-Symbolic Geometric Abstraction and Positioning}
\label{sec:rw_neusoga}

Neuro-symbolic AI combines the perceptual strengths of neural models with the interpretability and rigor of symbolic mathematics, with notable progress in symbolic regression and concept learning such as Deep Symbolic Regression~\cite{petersen2021deepsr}, AI-Feynman~\cite{udrescu2020aifeynman},  and Neuro-Symbolic Concept Learners~\cite{mao2019nscl}. Extending this paradigm to spatial computing, Neuro-Symbolic Geometric Abstraction (NeuSOGA)~\cite{li2026neusoga} and NeuSOGA3D~\cite{li2026neusoga3d} formulate geometric understanding as transforming observations into continuous, closed-form symbolic implicit representations. However, prior NeuSOGA formulations do not address sparse multi-view 2.5D solid reconstruction under real-world sensing constraints such as missing GT silhouettes, sharp depth cliffs, and cross-view occlusions.

NeuSOGA2.5D occupies a distinct position across these four research lines. Rather than using neural networks to learn or optimize 3D geometry, NeuSOGA2.5D restricts its neural stage strictly to zero-shot 2D silhouette extraction (using pre-trained Meta SAM with two-pass logit refinement and foveated close-up ROI inspection). Once multi-loop silhouettes are extracted, the entire 3D reconstruction---combining 2D implicit polygon splines~\cite{li2009piecewise}, adaptive local PSP-spline depth surfaces~\cite{li2011partial}, feature-aware halfspace blending, and $3\times 3$ visibility-guarded intersection approximation~\cite{li2007smooth}---is strictly analytical, training-free, and pure piecewise-polynomial. This synthesis avoids voxel discretization, 3D pretraining, per-scene neural optimization, and Gaussian primitive fitting while delivering sub-second symbolic solid construction and direct mesh-free raytracing.

% =============================================================================
% SECTION 3: METHODOLOGY
% =============================================================================
\section{Methodology}
\label{sec:methodology}

\textbf{NeuSOGA2.5D} is a training-free, zero-ground-truth (zero-GT) neuro-symbolic framework that reconstructs a single closed-form, smooth, pure piecewise-polynomial 3D implicit solid $F_{\mathrm{obj}}(\mathbf{x}_w) \in [0,1]$ (and composite scene solid $F_{\mathrm{world}}(\mathbf{x}_w) \in [0,1]$) from multi-view 2.5D observations. The symbolic core of NeuSOGA2.5D is built directly upon four unified piecewise-polynomial geometric modelling primitives: (i) smooth unit step functions and constructive explicit/implicit surface fitting~\cite{li2006constructive}, (ii) 2D area implicit polygon splines for implicit silhouette modelling~\cite{li2009piecewise}, (iii) Partial Shape-Preserving Splines (PSPS) for explicit 2.5D depth-surface modelling~\cite{li2011partial}, and (iv) smooth piecewise-polynomial blending operations ($\min_{2,\delta}$ / \texttt{soft\_min2}) for constructive multi-view solid fusion~\cite{li2007smooth}. Crucially, every symbolic component in our representation is a piecewise polynomial of degree at most three whose evaluation requires \emph{only floating-point additions and multiplications}---avoiding transcendental functions (such as exponentials, logarithms, or trigonometric evaluations) throughout implicit field queries and ray-marching.

\subsection{Foundational Piecewise-Polynomial Operators}
\label{sec:foundations}

All symbolic components in NeuSOGA2.5D are constructed from two elementary $C^2$-continuous piecewise-polynomial building blocks:

\paragraph{Degree-3 Smooth Unit Step Function~\cite{li2006constructive,li2011partial}.}

Starting from the Heaviside step function $H_0$, the cubic ($C^2$-continuous) smooth unit step function $H_3(s)$ with normalized rising range $[-1,1]$ is defined using $t = \frac{3}{2}(s+1)$ as
\begin{equation}
H_3(s) = \begin{cases}
0, & s \le -1, \\
\frac{9}{16}(s+1)^3, & -1 < s \le -\frac{1}{3}, \\
\frac{1}{2} + \frac{9}{8}s - \frac{9}{8}s^3, & -\frac{1}{3} < s \le \frac{1}{3}, \\
1 - \frac{9}{16}(1-s)^3, & \frac{1}{3} < s < 1, \\
1, & s \ge 1.
\end{cases}
\label{eq:h3}
\end{equation}

which satisfies $H_3(s) + H_3(-s) = 1$ and $H_3(0) = \tfrac{1}{2}$. Introducing a rising range parameter $\delta > 0$ yields $H_{3,\delta}(x) = H_3(x/\delta)$, from which smooth gate functions and univariate PSP-spline basis functions $B_{[a,b],\delta}^{(3)}(x) = H_{3,\delta}(x-a) - H_{3,\delta}(x-b)$ are formed using only additions and multiplications~\cite{li2006constructive,li2011partial}.

\paragraph{Piecewise-Polynomial Intersection Approximation Blending~\cite{li2007smooth}.}
To fuse implicit occupancies smoothly while preserving exact geometry outside a controllable blending range $\delta > 0$, we use the degree-2 upper smooth absolute function~\cite{li2007smooth}:
\begin{equation}
|x|_2 = \begin{cases}
|x|, & |x| > 2, \\
\frac{1}{2}x^2\!\left(1 - \frac{1}{6}|x|\right) + \frac{2}{3}, & |x| \le 2,
\end{cases}
\qquad
|x|_{2,\delta} = \frac{\delta}{2}\left|\frac{2x}{\delta}\right|_2.
\label{eq:abs2}
\end{equation}
Substituting $|x-y|_{2,\delta}$ into $\min(x,y) = \frac{1}{2}(x+y - |x-y|)$ yields the $C^2$-continuous intersection approximation operator (\texttt{soft\_min2}) and its dual union operator (\texttt{soft\_max2})~\cite{li2007smooth}:
\begin{equation}
\min_{2,\delta}(x,y) = -\max_{2,\delta}(-x,-y) = \frac{1}{2}\!\left(x + y - |x-y|_{2,\delta}\right),
\label{eq:min2}
\end{equation}
which is strictly $C^2$, piecewise cubic, evaluated purely via additions and multiplications, and identical to $\min(x,y)$ whenever $|x-y| \ge \delta$.

\subsection{Dual-Mode 2.5D Input and Canonical View Preparation}
\label{sec:canonical_ortho}

NeuSOGA2.5D accepts two calibrated input regimes and maps both into a unified symbolic spline representation:

\paragraph{Path A: Direct Calibrated 2.5D Sensor / Synthetic Inputs.}
When calibrated 2.5D depth maps $d_{\mathrm{raw}}^{(k)} > 0$ are directly available (e.g., RGB-D sensors or synthetic 2.5D datasets such as NeRF-Synthetic with $K=3$ orthogonal/wide-baseline views), no $\mathrm{Sim}(3)$ scale alignment, volumetric TSDF fusion, or plane fitting is required. Each calibrated camera frame $(u_k, v_k, d_k)$ directly provides the 2.5D depth grid and validity mask, with cross-view depth consistency enforced across views before spline fitting.

\paragraph{Path B: Multi-View RGB Lifting and Canonical Orthographic Framing.}
When only unstructured multi-view RGB images $\{(\mathbf{I}_m, \mathbf{T}_m, \mathbf{K}_m)\}_{m=1}^M$ are captured without a depth sensor, per-view neural depth predictions are globally scale-aligned via $\mathrm{Sim}(3)$ camera registration and integrated into a $\cos^2\alpha$-weighted world-space signed distance manifold (isolating foreground relief above a 3D RANSAC supporting plane $(\mathbf{P}_0, \mathbf{n}_w)$ when present). To eliminate $1/z$ projective distortion and diverging frustum facets, we re-project the synchronized manifold onto $K$ tight foreground-centered \emph{canonical Euclidean orthographic frames} $\{(\mathbf{R}_k, \mathbf{c}_0)\}_{k=0}^{K-1}$, yielding local affine coordinates $(x_k, y_k, z_k)^\top = \mathbf{R}_k(\mathbf{x}_w - \mathbf{c}_0)$, normalized coordinates $(u_k, v_k) = (x_k/(2S),\, y_k/(2S)) \in [-0.5, 0.5]^2$, and ray depth $d_k = z_k + L_{\mathrm{half}}$ on uniform metric grids of size $N_o \times N_o$.

\subsection{Depth-Domain Silhouette Extraction via 2D Area Implicit Splines}
\label{sec:neusoga_sil}

\paragraph{Zero-GT Depth-Domain Segmentation and Non-Shrinking Fairing.}
In real-world captures, segmenting colored RGB images directly causes background texture clutter (e.g., patterned wallpaper) and cast shadows to leak into object silhouettes. Instead, we render each orthographic depth map $z^{(k)}$ into a clean grayscale depth-relief image (zeroing out background below the supporting plane) and apply pre-trained SAM (\texttt{vit\_b})~\cite{kirillov2023segment} at $2\times$ sub-pixel resolution, prompted automatically by interior positive points from the Euclidean distance-transform core and negative points from the confirmed-zero exterior ring. To remove discrete pixel staircases without shrinking slender anatomy, we smooth the 2D Euclidean signed distance field of each binary mask and apply non-shrinking Taubin $(\lambda, \mu)$ curve fairing~\cite{taubin1995signal} to extract oriented closed polygonal loops $\{\mathcal{C}_{k,\ell}\}$ (counter-clockwise for outer boundaries, clockwise for interior holes).

\paragraph{Symbolic 2D Area Implicit Polygon Spline~\cite{li2009piecewise}.}
Following the area-based implicit polygon spline formulation of Li and Tian~\cite{li2009piecewise}, each multi-loop control polygon $\Delta_k$ is converted into a $C^2$-continuous implicit occupancy field via signed summation over its directed edges:
\begin{strip}
\begin{equation}
f_{\mathrm{sil}}^{(k)}(u_k, v_k) = \mathrm{clamp}_{[0,1]}\!\left( \sum_{\ell} \sum_{(P_i, P_{i+1}) \in \mathcal{C}_{k,\ell}} \mathrm{sign}(x_i - x_{i+1})\, \tilde{\mathbb{L}}_{\delta_{\mathrm{sp}}}^{(3)}(u_k, v_k; P_i, P_{i+1}) \right),
\label{eq:imp_poly}
\end{equation}
\end{strip}
where $\delta_{\mathrm{sp}}$ is the metric-calibrated normalized silhouette transition width. While~\cite{li2009piecewise} evaluates the exact $C^2$ implicit edge $\mathbb{L}_{\delta}^{(3)}$ via a 16-point bivariate box-convolution stencil $\Omega_{\alpha,\beta,\delta}^{(3)}$, we employ a separable $H_3$-based implicit edge kernel
\begin{strip}
\begin{equation}
\tilde{\mathbb{L}}_{\delta_{\mathrm{sp}}}^{(3)}(u_k,v_k; P_i, P_{i+1}) = \bigl[H_{3,\delta_{\mathrm{sp}}}(u_k - u_{\mathrm{lo}}) - H_{3,\delta_{\mathrm{sp}}}(u_k - u_{\mathrm{hi}})\bigr]\bigl[1 - H_{3,\delta_{\mathrm{sp}}}(v_k - y_{\mathrm{edge}}(u_k))\bigr],
\label{eq:edge_kernel}
\end{equation}
\end{strip}
which preserves the exact signed-edge additivity, $C^2$ smoothness, and clockwise hole-subtraction properties of~\cite{li2009piecewise} while reducing per-edge evaluation to three 1D degree-3 polynomial $H_3$ calls (pure additions and multiplications).

\subsection{Explicit 2.5D Depth Modelling via Partial Shape-Preserving Splines}
\label{sec:psps_depth}

While the 2D area implicit spline~\cite{li2009piecewise} models the silhouette implicitly, each canonical orthographic depth map $z^{(k)}$ defines an \emph{explicit} surface over the viewplane. We therefore apply the same piecewise-polynomial spline framework in its explicit form---\textbf{Partial Shape-Preserving Splines (PSPS)}~\cite{li2011partial} and \textbf{constructive explicit surface fitting}~\cite{li2006constructive}---to represent the depth surface without oscillation or overshoot across steep anatomical gradients.

\paragraph{Compatible $C^1$ Tensor-Product PSPS Surface.}
After edge-preserving depth fairing and harmonic outward extrapolation across the silhouette transition collar (preventing boundary slope kinks), we compute overshoot-free Fritsch--Carlson harmonic partial derivatives $(g_x, g_y)$~\cite{fritsch1980monotone} and compatible symmetric mixed twist $g_{xy} = \tfrac{1}{2}(\partial_v g_x + \partial_u g_y)$ at every grid node $(c,r)$. For a query point $(p_u, p_v) = ((u_k + 0.5)N_o - 0.5,\, (v_k + 0.5)N_o - 0.5)$ inside cell $[c_0, c_0+1] \times [r_0, r_0+1]$ with local coordinates $s = p_u - c_0 \in [0,1]$ and $t = p_v - r_0 \in [0,1]$, the PSPS depth surface is evaluated via tensor-product cubic Hermite / PSP-spline polynomials:

\begin{equation}
z_{\mathrm{PSP}}^{(k)}(u_k, v_k) = \mathbf{h}(t)^{\!\top} \mathbf{M}_{\mathrm{PSPS}}\, \mathbf{h}(s),
\label{eq:psps_surf}
\end{equation}
where $\mathbf{h}(\tau) = \bigl[h_{00}(\tau),\, h_{01}(\tau),\, h_{10}(\tau),\, h_{11}(\tau)\bigr]^{\!\top}$ is the cubic Hermite basis vector and the $4 \times 4$ cell matrix is
\begin{equation*}
\mathbf{M}_{\mathrm{PSPS}} =
\begin{bmatrix}
z_{00}   & z_{10}   & g_{x,00}  & g_{x,10}  \\
z_{01}   & z_{11}   & g_{x,01}  & g_{x,11}  \\
g_{y,00} & g_{y,10} & g_{xy,00} & g_{xy,10} \\
g_{y,01} & g_{y,11} & g_{xy,01} & g_{xy,11}
\end{bmatrix}.
\end{equation*}

where $h_{00}(s) = 2s^3 - 3s^2 + 1$, $h_{01}(s) = -2s^3 + 3s^2$, $h_{10}(s) = s^3 - 2s^2 + s$, and $h_{11}(s) = s^3 - s^2$ are degree-3 polynomials evaluated solely with additions and multiplications. Because $(u_k, v_k, d_k)$ are Euclidean orthographic coordinates, tilted 3D planes are strictly linear in $(u_k, v_k)$ and are reproduced exactly without $1/z$ projective distortion.

\paragraph{PSPS Depth-Consistency Halfspace.}
Converting $z_{\mathrm{PSP}}^{(k)}$ into a smooth 3D occupancy halfspace via $H_{3,\delta_z}$~\cite{li2006constructive,li2011partial} yields
\begin{equation}
f_{\mathrm{depth}}^{(k)}(u_k, v_k, d_k) = H_{3,\delta_z}\!\bigl(d_k - (z_{\mathrm{PSP}}^{(k)}(u_k, v_k) - z_{\mathrm{tol}})\bigr),
\label{eq:psps_halfspace}
\end{equation}
where $\delta_z$ controls the surface transition thickness and $z_{\mathrm{tol}}$ compensates for the small analytical $\delta/6$ interior attenuation of $\min_{2,\delta}$ blending.

\subsection{Balanced Multi-View Constructive Implicit Solid}
\label{sec:cif_fusion}

For any 3D world point $\mathbf{x}_w$ mapping to $(u_k, v_k, d_k)$ in canonical view $k$, the per-view canonical implicit solid is formed via $C^2$ piecewise-polynomial intersection blending~\cite{li2007smooth}:
\begin{equation}
f_k(\mathbf{x}_w) = \min_{2,a_{\mathrm{view}}}\!\bigl(f_{\mathrm{sil}}^{(k)}(u_k, v_k),\, f_{\mathrm{depth}}^{(k)}(u_k, v_k, d_k)\bigr).
\label{eq:view_solid}
\end{equation}
To combine $K$ canonical views ($K \ge 3$) without sequential view-order bias or cumulative attenuation, we fuse $\{f_k(\mathbf{x}_w)\}_{k=0}^{K-1}$ using a symmetric, balanced binary-tree reduction of depth $\lceil \log_2 K \rceil$ built recursively from $\min_{2,a_{\mathrm{fuse}}}$ (\texttt{soft\_min2})~\cite{li2007smooth}:
\begin{equation}
F_{\mathrm{obj}}(\mathbf{x}_w) = \mathcal{T}_{\min_{2,a_{\mathrm{fuse}}}}\!\bigl(f_0(\mathbf{x}_w),\, f_1(\mathbf{x}_w),\, \dots,\, f_{K-1}(\mathbf{x}_w)\bigr),
\label{eq:world_solid}
\end{equation}
where each tree node pairs adjacent branches via $\min_{2,a_{\mathrm{fuse}}}(\cdot,\cdot)$. When a dominant supporting background plane $(\mathbf{P}_0, \mathbf{n}_w)$ is present, the complete scene solid is formed via the dual $C^2$ union operator~\cite{li2007smooth}:

\begin{equation}
\begin{aligned}
F_{\mathrm{world}}(\mathbf{x}_w) = \max_{2,\delta_{\mathrm{wall}}}\!\Bigl(&F_{\mathrm{obj}}(\mathbf{x}_w), \\
&H_{3,\delta_{\mathrm{wall}}}\!\bigl(-(\mathbf{x}_w - \mathbf{P}_0)\cdot \mathbf{n}_w\bigr)\Bigr).
\end{aligned}
\label{eq:scene_union}
\end{equation}

Because $F_{\mathrm{world}}(\mathbf{x}_w)$ is a closed-form, $C^2$-continuous piecewise-polynomial field composed entirely of additions and multiplications, novel views are rendered directly by ray-marching against the iso-surface $F_{\mathrm{world}}(\mathbf{x}_w) = 0.50$ with bisection root refinement and central-difference analytical normals.

% =============================================================================
% SECTION 4: EXPERIMENTS AND RESULTS
% =============================================================================

\section{Experiments and Results}
\label{sec:experiments}

\subsection{Experimental Setup and Zero-GT Protocol}
\label{sec:exp_setup}

We evaluate \textbf{NeuSOGA2.5D} across two complementary regimes: (1) all eight scenes of the \textbf{NeRF-Synthetic} test split (\texttt{lego}, \texttt{chair}, \texttt{drums}, \texttt{ficus}, \texttt{hotdog}, \texttt{materials}, \texttt{mic}, \texttt{ship}), covering smooth curved surfaces, sharp mechanical assemblies, thin 1D-like structures, and high-genus foliage; and (2) real-world multi-view captures (\texttt{fox}) paired with an analytical 3D ground-truth bust benchmark to validate world-space depth synchronization and canonical Euclidean orthographic encoding.

To enforce a strict \textbf{zero-ground-truth (zero-GT) regime}, input views access \emph{only} raw 2.5D depth maps (or pose-conditioned neural depth predictions) and RGB observations; ground-truth alpha masks and 3D surfaces are never accessed during segmentation, spline fitting, or implicit solid construction. Ground-truth references are loaded exclusively on unseen held-out test cameras to measure \textbf{Novel Silhouette IoU} ($\uparrow$), \textbf{Novel $Z$-MAE} ($\downarrow$), \textbf{Signed Depth Bias}, \textbf{3D Chamfer Distance} ($\mathrm{CD}\downarrow$), \textbf{95th-Percentile Hausdorff Distance} ($\mathrm{HD}_{95}\downarrow$), \textbf{Normal Angular Error} ($\downarrow$), and reference-free \textbf{Surface Normal Roughness} ($\overline{\Delta\theta}_n\downarrow$, the mean angle between adjacent foreground surface normals). All experiments run without neural network training on a single consumer GPU (for SAM \texttt{vit\_b}~\cite{kirillov2023segment} and depth prediction) and CPU (Numba-accelerated piecewise-polynomial spline evaluation and ray-marching).

\subsection{Multi-Scene Benchmark on NeRF-Synthetic}
\label{sec:nerf_benchmark}

For each NeRF-Synthetic scene, three canonical input views (front, side, top) are selected automatically by maximizing viewing-ray triad volume, and six disjoint views are held out for evaluation at working resolution $W=400$ and render resolution $240\times 240$ ($2\times 2$ rotated-grid supersampling). Table~\ref{tab:nerf_synthetic_benchmark} summarizes quantitative performance across all eight scenes. Operating entirely without training or GT silhouettes, NeuSOGA2.5D achieves a mean \textbf{Novel Silhouette IoU of 86.6\%}, a mean \textbf{Novel $Z$-MAE of 0.0605}, and a mean input depth fitting error (\textbf{Input MAE}) of \textbf{0.00336}. Steady-state construction of the complete $C^2$ piecewise-polynomial solid requires only \textbf{0.14s--0.30s} per scene (mean \textbf{0.22s}, excluding one-time Numba JIT compilation on the first scene).

\begin{table}[t]
\centering
\caption{Zero-GT, training-free 3-view reconstruction benchmark on the \textbf{NeRF-Synthetic} test split using 2D area implicit polygon splines~\cite{li2009piecewise}, $C^1$ PSPS depth halfspaces~\cite{li2011partial}, and $\min_{2,\delta}$ solid blending~\cite{li2007smooth}.}
\label{tab:nerf_synthetic_benchmark}
\resizebox{\linewidth}{!}{%
\begin{tabular}{lccccc}
\hline
\textbf{NeRF-Synthetic Scene} & \textbf{Input MAE} $\downarrow$ & \textbf{Novel Sil.\ IoU} $\uparrow$ & \textbf{Novel $Z$-MAE} $\downarrow$ & \textbf{Build (s)} & \textbf{RT/View (s)} \\
\hline
\texttt{lego}      & 0.00392 & 92.2\% & 0.0667 & 4.70$^*$ & 4.68 \\
\texttt{chair}     & 0.00341 & 92.9\% & 0.0397 & 0.17     & 3.25 \\
\texttt{drums}     & 0.00244 & 82.6\% & 0.0569 & 0.21     & 9.46 \\
\texttt{ficus}     & 0.00178 & 75.4\% & 0.0831 & 0.20     & 3.24 \\
\texttt{hotdog}    & 0.00402 & 87.7\% & 0.0459 & 0.27     & 1.92 \\
\texttt{materials} & 0.00341 & 81.2\% & 0.0509 & 0.26     & 3.75 \\
\texttt{mic}       & 0.00358 & 90.3\% & 0.0401 & 0.14     & 7.83 \\
\texttt{ship}      & 0.00428 & 90.7\% & 0.1003 & 0.30     & 4.62 \\
\hline
\textbf{Mean Across Scenes} & \textbf{0.00336} & \textbf{86.6\%} & \textbf{0.0605} & \textbf{0.22}$^\dagger$ & \textbf{4.84} \\
\hline
\end{tabular}%
}
\vspace{2pt}
\footnotesize{$^*$Includes one-time Numba JIT compilation warmup. $^\dagger$Mean steady-state build time across the remaining 7 scenes.}
\end{table}

On curved and mechanical objects, NeuSOGA2.5D exceeds 90\% novel-view IoU (\texttt{chair}: 92.9\%, \texttt{lego}: 92.2\%, \texttt{ship}: 90.7\%, \texttt{mic}: 90.3\%). Notably, overshoot-free PSPS halfspace blending prevents the slender masts of \texttt{ship} from flattening into the water basin, while compatible $C^1$ PSPS interpolation preserves smooth shading on \texttt{chair} and \texttt{hotdog} without pixel-terrace artifacts.

\begin{figure*}[p]
    \centering
    \includegraphics[width=\textwidth,height=0.82\textheight,keepaspectratio]{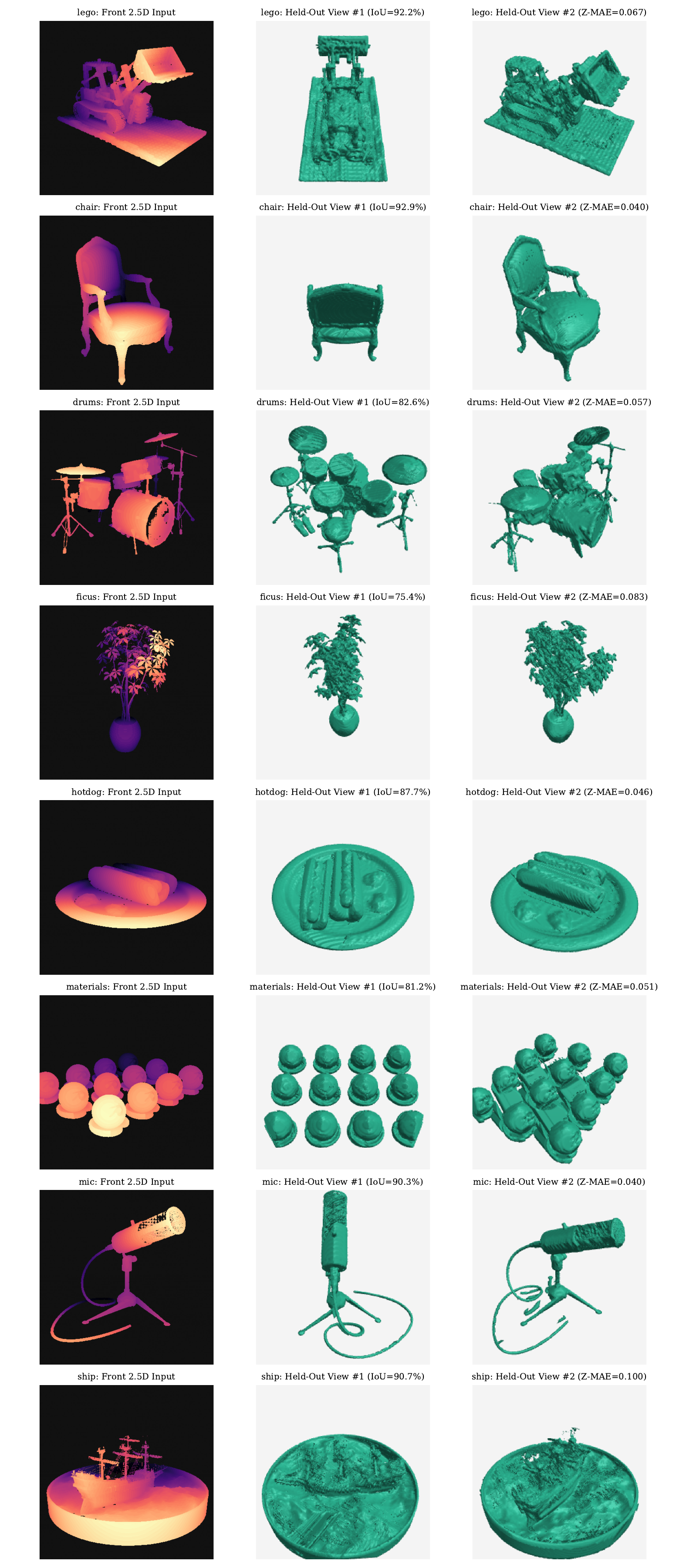}
    \caption{\textbf{Zero-GT 3-view reconstruction results across all eight NeRF-Synthetic scenes.} For each scene, we show the front 2.5D depth observation (left) alongside two unseen held-out novel viewpoints (middle and right) ray-marched directly from the reconstructed piecewise-polynomial implicit solid $F_{\mathrm{world}}(\mathbf{x}_w) = 0.50$. Using strictly three input views, zero training, and zero ground-truth alpha masks, 2D area implicit polygon splines~\cite{li2009piecewise} coupled with $C^1$ PSPS halfspaces~\cite{li2011partial} recover smooth curved surfaces (\texttt{chair}, \texttt{hotdog}), intricate mechanical assemblies (\texttt{lego}), slender 1D-like structures (\texttt{mic} cable, \texttt{drums} tripod stands, \texttt{ship} masts), and high-genus foliage (\texttt{ficus}).}
    \label{fig:nerf_synthetic_grid}
\end{figure*}

\subsection{Perspective vs.\ Canonical Orthographic Validation (Real-World \& 3D GT)}
\label{sec:persp_vs_ortho}

To evaluate real-world multi-view reconstruction and validate our architectural separation between perspective sensor acquisition and canonical Euclidean orthographic representation (Section~\ref{sec:canonical_ortho}), we benchmark \textbf{NeuSOGA2.5D} on the real-world multi-view \texttt{fox} capture sequence ($M=8$ uncropped training views, 2 held-out test cameras \texttt{\#13} and \texttt{\#1}) and on an analytical 3D ground-truth bust sculpture with realistic multi-view depth noise ($\pm 1.0\%$ per-view scale drift, Gaussian depth noise, and boundary smoothing). Both encoders operate on the exact same synchronized 3D world manifold and use identical metric-calibrated $C^1$ PSPS depth halfspaces, 2D area implicit polygon splines, and balanced binary-tree $\min_{2,\delta}$ (\texttt{soft\_min2}) blending operators.

\begin{table*}[t]
\centering
\caption{Head-to-head comparison between \textbf{Perspective} and \textbf{Tight Canonical Orthographic} NeuSOGA2.5D encoding across the real-world \texttt{fox} dataset (mean across held-out views \texttt{\#13} and \texttt{\#1}) and the 3D ground-truth bust benchmark (identical 8-view world-synchronized manifold).}
\label{tab:persp_vs_ortho}
\renewcommand{\arraystretch}{1.15}
\setlength{\tabcolsep}{6pt}
\footnotesize
\begin{tabular}{llccccccc}
\hline
\textbf{Benchmark} & \textbf{Configuration} & \textbf{Sil.\ IoU} $\uparrow$ & \textbf{$Z$-MAE} $\downarrow$ & \textbf{Bias} $\rightarrow 0$ & \textbf{CD ($\times 10^3$)} $\downarrow$ & \textbf{HD$_{95}$} $\downarrow$ & \textbf{Nrm.\ Err / Rgh} $\downarrow$ & \textbf{RT/View} \\
\hline
\multirow{4}{*}{\shortstack[l]{Real-World\\ \texttt{fox} (Held-out)}}
 & Persp ($8 \rightarrow 3$ Imp.) & 92.85\% & 0.0451 & $-0.0185$ & --- & --- & --- / $2.89^\circ$ & 0.39s \\
 & Persp ($8 \rightarrow 8$ Imp.) & 92.95\% & 0.0440 & $-0.0132$ & --- & --- & --- / $3.01^\circ$ & 0.41s \\
 & \textbf{Ortho ($8 \rightarrow 3$ Imp.)} & \textbf{93.04\%} & 0.0428 & $-0.0116$ & --- & --- & --- / $\mathbf{2.47^\circ}$ & \textbf{0.31s} \\
 & \textbf{Ortho ($8 \rightarrow 5$ Imp.)} & 93.01\% & \textbf{0.0427} & $\mathbf{-0.0105}$ & --- & --- & --- / $2.60^\circ$ & 0.32s \\
\hline
\multirow{4}{*}{\shortstack[l]{Synthetic 3D\\ Ground Truth}}
 & Persp ($8 \rightarrow 3$ Imp.) & 95.92\% & 0.00502 & $-0.00133$ & 3.831 & 0.0086 & $17.50^\circ$ / $6.77^\circ$ & 0.51s \\
 & Persp ($8 \rightarrow 8$ Imp.) & 94.65\% & 0.00517 & $+0.00042$ & 3.865 & 0.0102 & $18.93^\circ$ / $7.48^\circ$ & 0.58s \\
 & \textbf{Ortho ($8 \rightarrow 3$ Imp.)} & \textbf{96.01\%} & \textbf{0.00399} & $+0.00073$ & \textbf{2.822} & \textbf{0.0081} & $\mathbf{14.51^\circ}$ / $\mathbf{6.61^\circ}$ & 0.42s \\
 & \textbf{Ortho ($8 \rightarrow 5$ Imp.)} & 95.88\% & 0.00404 & $+0.00104$ & 2.856 & 0.0083 & $14.83^\circ$ / $6.69^\circ$ & \textbf{0.41s} \\
\hline
\end{tabular}
\end{table*}

\begin{figure*}[tb]
    \centering
    \includegraphics[width=0.98\textwidth,height=0.45\textheight,keepaspectratio]{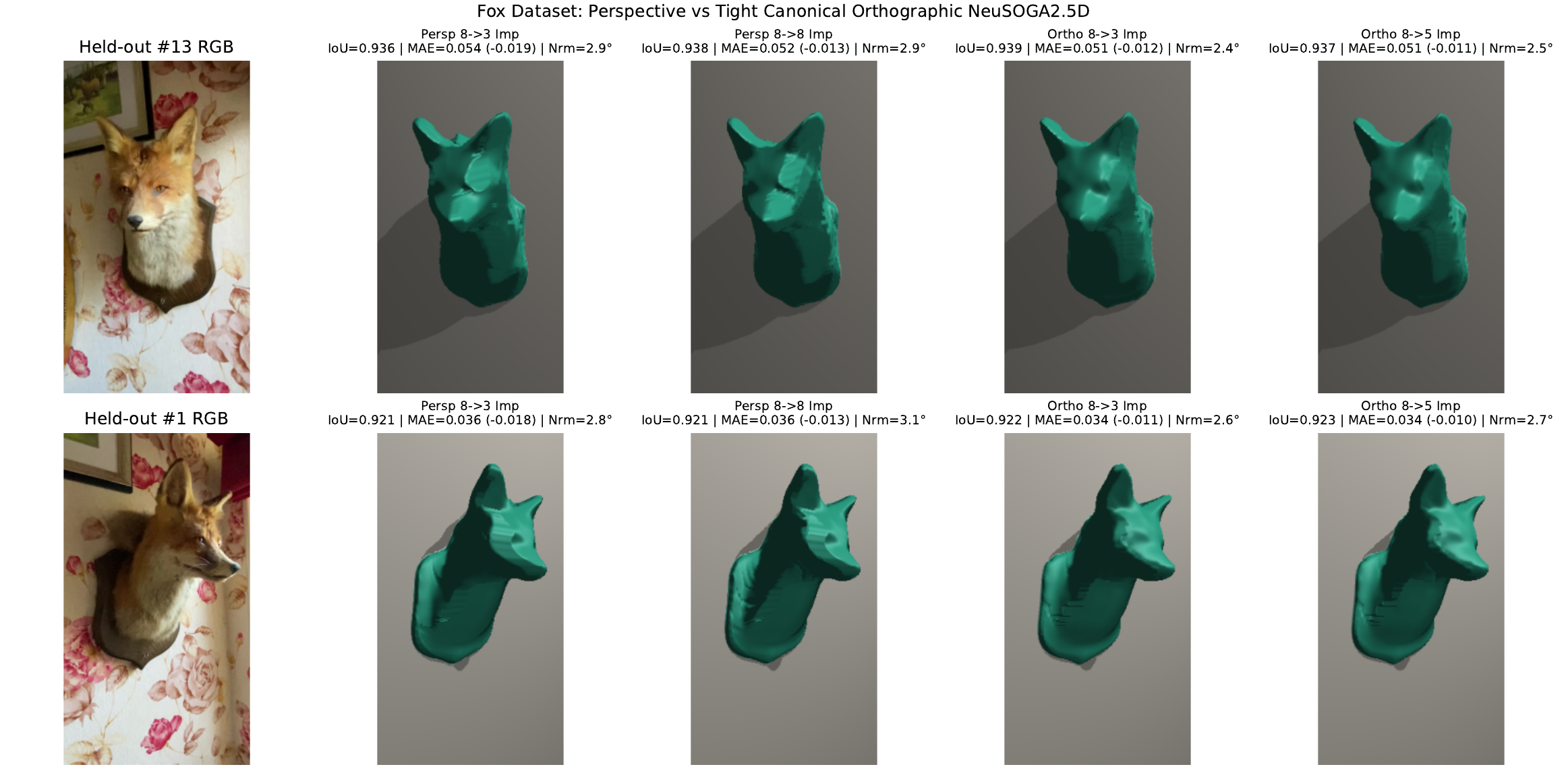}
    \caption{\textbf{Perspective vs.\ Tight Canonical Orthographic NeuSOGA2.5D on the real-world \texttt{fox} dataset.} Evaluated on unseen held-out cameras (\texttt{\#13}, top; \texttt{\#1}, bottom) from the identical 8-view world-synchronized manifold, tight canonical orthographic encoding eliminates the planar cheek/muzzle facets and grazing plaque striations of perspective cones. Subplot headers show per-view metrics; across both held-out cameras (Table~\ref{tab:persp_vs_ortho}), \textbf{Ortho} ($\mathbf{8\rightarrow 3}$) achieves the highest mean silhouette IoU (\textbf{93.04\%}), smoothest surface normals ($\mathbf{2.47^\circ}$), and fastest rendering (\textbf{0.31s/view}), while \textbf{Ortho} ($\mathbf{8\rightarrow 5}$) attains the lowest mean $Z$-MAE (\textbf{0.0427}).}
    \label{fig:persp_vs_ortho}
\end{figure*}

Table~\ref{tab:persp_vs_ortho} and Figure~\ref{fig:persp_vs_ortho} demonstrate three clear advantages of tight canonical orthographic encoding:
\begin{itemize}
    \item \textbf{Higher 3D Geometric \& Normal Accuracy:} Because Euclidean orthographic coordinates avoid $1/z$ projective distortion and maintain uniform metric cell spacing, \textbf{Ortho ($8\rightarrow 3$)} reduces 3D Chamfer Distance by \textbf{26.3\%} ($3.831\times 10^{-3} \rightarrow 2.822\times 10^{-3}$), lowers true surface normal error by \textbf{$2.99^\circ$} ($17.50^\circ \rightarrow 14.51^\circ$), and cuts $Z$-MAE by \textbf{20.5\%} on the 3D ground-truth benchmark. On the real-world \texttt{fox} dataset, it simultaneously improves Novel Silhouette IoU (\textbf{93.04\%}), reduces $Z$-MAE by \textbf{5.1\%}, and cuts signed depth bias magnitude by \textbf{37.3\%}.
    \item \textbf{Elimination of Perspective Frustum Faceting:} Whereas intersecting perspective cones produces planar cheek facets and grazing flank striations (raising normal roughness to $2.89^\circ$--$3.01^\circ$ on \texttt{fox}), tight canonical orthographic prisms yield continuous organic curvature and lower normal roughness (\textbf{$2.47^\circ$}, a \textbf{14.5\%} reduction).
    \item \textbf{Compactness \& Faster Ray-Marching:} Just $K=3$ canonical orthographic views (\texttt{Ortho $8\rightarrow 3$}) match or outperform $K=5$ orthographic views and $M=8$ perspective views in 3D accuracy and surface smoothness while accelerating novel-view rendering by \textbf{20.5\%} on \texttt{fox} (\textbf{0.31s/view}) and \textbf{17.6\%} on the 3D benchmark (\textbf{0.42s/view}).
\end{itemize}

\subsection{Progressive \& Component Ablation Studies}
\label{sec:ablations}

\paragraph{Progressive Zero-GT Silhouette \& Spline Refinement.}
Table~\ref{tab:progressive_ablation} isolates the contribution of each segmentation and spline refinement stage across all eight NeRF-Synthetic scenes under the strict 3-view zero-GT protocol: (i) \textbf{Single-Pass SAM}, (ii) \textbf{Two-Pass SAM Logit Refinement} with interior-hole negative prompting, and (iii) \textbf{Full Foveated Close-Up SAM + $C^1$ PSPS}. Two-pass logit refinement yields +1.5\% mean IoU and reduces mean $Z$-MAE by 6.3\%, with the largest gains on high-genus, thin-structure scenes (\texttt{drums}: +4.7\% IoU; \texttt{ficus}: +3.8\% IoU; \texttt{mic}: +2.6\% IoU). Adding foveated close-up ROI inspection and compatible PSPS interpolation delivers a further consistent gain across every scene (+0.4\% mean IoU, zero regressions), pushing \texttt{mic} to 90.3\% IoU and \texttt{ficus} to 75.4\% (+5.4\% total over single-pass).

\begin{table}[t]
\centering
\caption{Progressive zero-GT ablation across all 8 \textbf{NeRF-Synthetic} scenes (strictly 3 input views, no extra viewpoints).}
\label{tab:progressive_ablation}
\resizebox{\linewidth}{!}{%
\begin{tabular}{lcccccc}
\hline
 & \multicolumn{2}{c}{\textbf{Single-Pass SAM}} & \multicolumn{2}{c}{\textbf{Two-Pass Logit Ref.}} & \multicolumn{2}{c}{\textbf{Foveated Close-Up (Full)}} \\
\textbf{Scene} & \textbf{IoU} $\uparrow$ & \textbf{$Z$-MAE} $\downarrow$ & \textbf{IoU} $\uparrow$ & \textbf{$Z$-MAE} $\downarrow$ & \textbf{IoU} $\uparrow$ & \textbf{$Z$-MAE} $\downarrow$ \\
\hline
\texttt{lego}      & 91.9\% & 0.0673 & 91.9\% & \textbf{0.0659} & \textbf{92.2\%} & 0.0667 \\
\texttt{chair}     & 92.8\% & \textbf{0.0392} & 92.7\% & 0.0404 & \textbf{92.9\%} & 0.0397 \\
\texttt{drums}     & 77.3\% & 0.0717 & 82.0\% & 0.0576 & \textbf{82.6\%} & \textbf{0.0569} \\
\texttt{ficus}     & 70.0\% & 0.0932 & 73.8\% & 0.0837 & \textbf{75.4\%} & \textbf{0.0831} \\
\texttt{hotdog}    & 87.5\% & 0.0503 & \textbf{87.7\%} & 0.0460 & \textbf{87.7\%} & \textbf{0.0459} \\
\texttt{materials} & 80.5\% & 0.0510 & 81.0\% & 0.0523 & \textbf{81.2\%} & \textbf{0.0509} \\
\texttt{mic}       & 86.9\% & 0.0449 & 89.5\% & 0.0412 & \textbf{90.3\%} & \textbf{0.0401} \\
\texttt{ship}      & 90.3\% & 0.1037 & \textbf{90.7\%} & 0.1018 & \textbf{90.7\%} & \textbf{0.1003} \\
\hline
\textbf{Mean}      & 84.7\% & 0.0652 & 86.2\% & 0.0611 & \textbf{86.6\%} & \textbf{0.0605} \\
\hline
\end{tabular}%
}
\end{table}

\begin{figure*}[t]
    \centering
    \makebox[0.245\textwidth][c]{\footnotesize (a) Planar Partition}\hfill
    \makebox[0.245\textwidth][c]{\footnotesize (b) Full NeuSOGA2.5D (92.2\%)}\hfill
    \makebox[0.245\textwidth][c]{\footnotesize (c) w/o Visibility Guard}\hfill
    \makebox[0.245\textwidth][c]{\footnotesize (d) Outer Loop Only (91.4\%)}\\[3pt]
    \includegraphics[width=\textwidth]{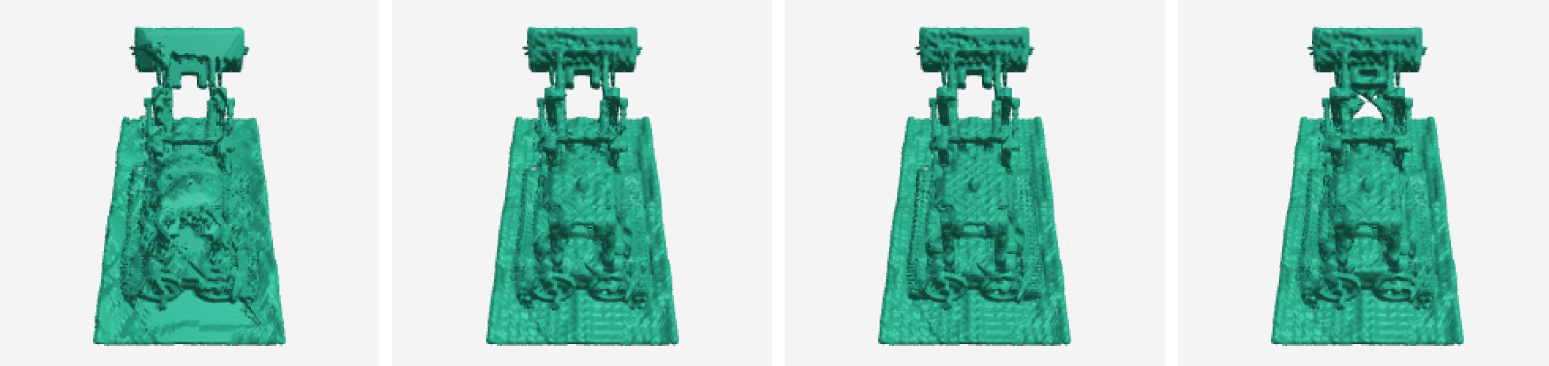}
    \caption{\textbf{Component ablation on the \texttt{lego} scene (zero-GT 3-view reconstruction).} We compare held-out novel-view renderings across four symbolic and geometric configurations: (a) piecewise-planar 2D polygonal region partitioning in place of PSPS, (b) our full \textbf{NeuSOGA2.5D} pipeline (92.2\% IoU), (c) omitting cross-view depth synchronization/visibility guarding, and (d) retaining only outer silhouette loops without nested interior hole loops (91.4\% IoU).}
    \label{fig:nerf_ablation}
\end{figure*}

\paragraph{Symbolic Component Ablation.}
Figure~\ref{fig:nerf_ablation} ablates four symbolic configurations on the \texttt{lego} scene under the identical zero-GT 3-view protocol:
\begin{itemize}
    \item \textbf{(a) Piecewise-Planar Partitioning vs.\ $C^1$ PSPS:} Replacing our $C^1$ tensor-product PSPS depth surface with piecewise-planar 2D polygonal depth quantization introduces planar faceting and step artifacts along the loader bucket and chassis, whereas PSPS preserves smooth surface continuity while keeping mechanical edges crisp.
    \item \textbf{(b) Full NeuSOGA2.5D (92.2\% IoU):} Combining native-resolution 2D area implicit polygon splines, $C^1$ PSPS depth halfspaces, and cross-view depth consistency yields the cleanest overall 3D geometry, preserving both sharp outer boundaries and interior mechanical cavities.
    \item \textbf{(c) w/o Cross-View Depth Consistency:} Disabling cross-view visibility/depth synchronization allows occluded background depths from one view to carve into foreground geometry observed cleanly in another view around self-occluding parts such as the lift arms and cab.
    \item \textbf{(d) w/o Interior Silhouette Loops (Outer Only, 91.4\% IoU):} Restricting the 2D area implicit spline to counter-clockwise outer loops seals off nested interior openings (the hollow cab windows and open excavator linkages), reducing Novel Silhouette IoU by $-0.8\%$ and altering the object's true topological genus.
\end{itemize}

\subsection{Comparison with Discrete Volumetric Baselines}
\label{sec:external_baselines}

To directly evaluate the benefits of our analytical piecewise-polynomial representation against standard discrete volumetric reconstruction, Table~\ref{tab:external_baselines} compares \textbf{NeuSOGA2.5D} against 3-view \textbf{TSDF Volume Fusion ($128^3$)} using the exact same three calibrated input views, camera poses, and zero-GT masks across all eight NeRF-Synthetic scenes.

\begin{table}[t]
\centering
\caption{Comparison against 3-view discrete volumetric \textbf{TSDF Fusion ($128^3$)} across all eight NeRF-Synthetic scenes using identical input views and zero-GT silhouettes.}
\label{tab:external_baselines}
\resizebox{\linewidth}{!}{%
\begin{tabular}{lccccc}
\hline
 & \multicolumn{2}{c}{\textbf{TSDF Fusion ($128^3$)}} & \multicolumn{2}{c}{\textbf{NeuSOGA2.5D (Ours)}} & \\
\textbf{Scene} & \textbf{Sil.\ IoU} $\uparrow$ & \textbf{$Z$-MAE} $\downarrow$ & \textbf{Sil.\ IoU} $\uparrow$ & \textbf{$Z$-MAE} $\downarrow$ & \textbf{$\Delta$ IoU} \\
\hline
\texttt{lego}      & 88.5\% & \textbf{0.0581} & \textbf{92.2\%} & 0.0667 & +3.7\% \\
\texttt{chair}     & 86.0\% & 0.0404 & \textbf{92.9\%} & \textbf{0.0397} & +6.9\% \\
\texttt{drums}     & 71.1\% & 0.0819 & \textbf{82.6\%} & \textbf{0.0569} & +11.5\% \\
\texttt{ficus}     & 67.1\% & 0.1334 & \textbf{75.4\%} & \textbf{0.0831} & +8.3\% \\
\texttt{hotdog}    & 86.9\% & \textbf{0.0274} & \textbf{87.7\%} & 0.0459 & +0.8\% \\
\texttt{materials} & 79.6\% & \textbf{0.0488} & \textbf{81.2\%} & 0.0509 & +1.6\% \\
\texttt{mic}       & 65.7\% & 0.0445 & \textbf{90.3\%} & \textbf{0.0401} & \textbf{+24.6\%} \\
\texttt{ship}      & 88.8\% & \textbf{0.0643} & \textbf{90.7\%} & 0.1003 & +1.9\% \\
\hline
\textbf{Mean}      & 79.2\% & 0.0624 & \textbf{86.6\%} & \textbf{0.0605} & \textbf{+7.4\%} \\
\hline
\end{tabular}%
}
\end{table}

NeuSOGA2.5D outperforms TSDF-$128^3$ on every scene in Novel Silhouette IoU (+7.4\% mean gain) while achieving lower mean Novel $Z$-MAE (0.0605 vs.\ 0.0624). While discrete TSDF grids perform competitively on compact, low-genus objects (\texttt{hotdog}, \texttt{lego}), fixed voxel discretization degrades slender and high-genus structures: NeuSOGA2.5D surpasses TSDF-$128^3$ by \textbf{+24.6\%} IoU on \texttt{mic}, \textbf{+11.5\%} on \texttt{drums}, and \textbf{+8.3\%} on \texttt{ficus} (a 37.7\% $Z$-MAE reduction on \texttt{ficus}), confirming that resolution-independent 2D area implicit polygon splines and $C^1$ PSPS depth fields avoid volumetric aliasing and thin-structure perforation.

\subsection{Robustness to Sensor Noise and Background Clutter}
\label{sec:robustness}

To assess RGB-D applicability under imperfect sensing, Table~\ref{tab:robustness_stress} evaluates Zero-GT NeuSOGA2.5D on \texttt{lego}, \texttt{chair}, and \texttt{mic} under additive Gaussian depth noise ($\sigma_z \in \{0.5\%, 1.0\%, 2.0\%\}$ of $\Delta Z$), 10\% random missing depth returns, and cluttered textured backgrounds.

\begin{table}[t]
\centering
\caption{Robustness stress test of Zero-GT NeuSOGA2.5D under simulated RGB-D depth noise, 10\% random depth dropouts, and cluttered textured backgrounds (mean across \texttt{lego}, \texttt{chair}, and \texttt{mic}).}
\label{tab:robustness_stress}
\resizebox{\linewidth}{!}{%
\begin{tabular}{lcccc}
\hline
\textbf{Perturbation Condition} & \texttt{lego} \textbf{IoU} & \texttt{chair} \textbf{IoU} & \texttt{mic} \textbf{IoU} & \textbf{Mean IoU / $Z$-MAE} \\
\hline
Clean (Reference)      & 92.6\% & 92.7\% & 90.3\% & 91.9\% / 0.0488 \\
Depth Noise 0.5\%      & 92.5\% & 92.8\% & 90.1\% & 91.8\% / 0.0491 \\
Depth Noise 1.0\%      & 92.3\% & 92.7\% & 89.7\% & 91.6\% / 0.0510 \\
Depth Noise 2.0\%      & 91.3\% & 92.5\% & 88.6\% & 90.8\% / 0.0621 \\
10\% Depth Dropouts    & 76.5\% & 61.0\% & 88.1\% & 75.2\% / 0.1221 \\
Cluttered Textured BG  & 92.5\% & 92.6\% & 82.6\% & 89.2\% / 0.0541 \\
\hline
\end{tabular}%
}
\end{table}

Even at severe 2.0\% depth noise, mean Silhouette IoU decreases by only 1.1\% ($91.9\% \rightarrow 90.8\%$) because edge-aware PSPS filtering and harmonic derivative estimation regularize noisy samples. Similarly, compositing cluttered textured backgrounds leaves \texttt{lego} (92.5\%) and \texttt{chair} (92.6\%) virtually unchanged ($-0.1\%$ IoU), while depth-domain segmentation avoids background pattern leakage. Heavy random single-pixel depth dropouts (10\%) trigger false interior-hole prompts on broad surfaces (\texttt{chair}: 61.0\%, \texttt{lego}: 76.5\%), which is readily mitigated in practice by morphological hole-closing of the raw depth-validity mask prior to contour extraction.

\subsection{Qualitative Analysis and Limitations}
\label{sec:qualitative}

Across both synthetic benchmarks (Figure~\ref{fig:nerf_synthetic_grid}) and real-world captures (Figure~\ref{fig:persp_vs_ortho}), NeuSOGA2.5D reconstructs smooth organic anatomy, sharp mechanical features, and multi-loop topologies without neural training. Two intrinsic limitations remain: (i) in \texttt{materials} (81.2\% IoU), occlusion bridges connect aligned spheres where empty space behind a front sphere is occluded from all three viewing directions---a fundamental geometric property of finite-view visual-hull intersection; and (ii) in real-world captures with heavy depth noise or grazing oblique walls, mild cumulative smoothing in the upstream depth synchronization can slightly round sharp bevels or thin ear concavities, which can be addressed via higher-resolution depth priors or active next-best-view selection.
%================================================
% Conlustion

% ================================================

\section{Conclusion}
\label{sec:conclusion}

This paper presented \textbf{NeuSOGA2.5D}, a training-free, zero-ground-truth (zero-GT) neuro-symbolic framework for reconstructing closed-form, $C^2$-continuous, pure piecewise-polynomial 3D implicit solids from sparse calibrated observations. Rather than relying on per-scene neural optimization, radiance-field estimation, or Gaussian primitive fitting, NeuSOGA2.5D formulates 3D reconstruction as observation-driven geometric abstraction. Unifying direct calibrated 2.5D sensor/synthetic inputs (bypassing volumetric fusion) and unstructured multi-view RGB captures lifted into tight foreground-centered \emph{canonical Euclidean orthographic frames} (eliminating $1/z$ projective distortion and frustum faceting), the pipeline combines zero-GT segmentation, 2D signed-distance smoothing, and non-shrinking Taubin fairing with three analytical symbolic stages: $C^2$ 2D area implicit polygon splines, overshoot-free $C^1$ tensor-product \textbf{Partial Shape-Preserving Splines (PSPS)} with Fritsch--Carlson harmonic slopes and compatible mixed twist $g_{xy}$, and symmetric balanced binary-tree $\min_{2,\delta}$ (\texttt{soft\_min2}) solid fusion. Every spline and blending operator is a piecewise polynomial of degree at most three evaluated \emph{strictly via floating-point additions and multiplications}, yielding a final solid representation free of voxel grids, triangle meshes, rational divisions, or transcendental evaluations.

Across all eight scenes of the \textbf{NeRF-Synthetic} benchmark using strictly three input views and zero GT alpha supervision, NeuSOGA2.5D achieves a mean \textbf{Novel Silhouette IoU of 86.6\%} (\textbf{+7.4\%} over discrete TSDF-$128^3$ fusion) and a mean \textbf{Novel $Z$-MAE of 0.0605}, constructing each symbolic solid in a mean steady-state time of \textbf{0.22s}. Progressive and component ablations confirm that multi-pass/foveated silhouette refinement (+1.9\% mean IoU over single-pass SAM), $C^1$ PSPS depth halfspaces, cross-view depth consistency, and nested interior silhouette loops are each essential for preserving thin geometry, sharp depth cliffs, and true topological genus, while stress tests demonstrate strong resilience to depth noise and background clutter. On real-world multi-view captures (\texttt{fox}) and 3D ground-truth benchmarks, tight canonical orthographic encoding further reaches \textbf{93.04\%} Novel Silhouette IoU, reduces 3D Chamfer Distance by \textbf{26.3\%} and surface normal roughness by \textbf{14.5\%} over perspective encoding, and renders unseen viewpoints via direct mesh-free ray-marching in \textbf{0.31s/view}.

Several limitations remain. First, because sparse-view intersection relies on a finite set of viewing directions, empty space occluded from all input viewpoints can leave residual shadow corridors between closely aligned objects (as observed in \texttt{materials}). Second, on extremely dense foliage (\texttt{ficus}) or deep shadows (\texttt{drums}), fine sub-pixel gaps can still be partially missed by the compact \texttt{vit\_b} SAM mask decoder, and heavy random depth dropouts can induce false interior-hole prompts without morphological pre-filtering. Third, in real-world multi-view RGB captures with noisy neural depth predictions or grazing oblique surfaces, mild cumulative smoothing in the upstream depth synchronization can slightly round sharp bevels or thin concavities, while uncalibrated poses, transparent/specular materials, and dynamic outdoor scenes remain challenging.

Future work will address these limitations along four directions: (1) upgrading the front-end to higher-resolution segmentation and depth-estimation backbones (e.g., SAM~2) with uncertainty-aware occupancy reasoning for noisy real-world RGB-D and RGB captures; (2) introducing active next-best-view planning to resolve 3D occlusion corridors automatically; (3) extending the canonical orthographic PSPS representation to dynamic and large-scale environments for embodied robotic perception; and (4) integrating NeuSOGA2.5D with NeuSOGA3D to support automatic symbolic shape discovery, geometric knowledge extraction, and observation-driven digital twins. More broadly, NeuSOGA2.5D demonstrates that accurate, interpretable 3D reconstruction need not depend solely on discretization or learned latent optimization, establishing a practical bridge between sparse 2.5D perception and analytical geometric modelling.

\bibliographystyle{plain}
\bibliography{references}

\end{document}